\documentclass[3p]{elsarticle}
\usepackage{float}
\usepackage{graphicx}
\usepackage{amsmath}
\usepackage{amssymb}
\usepackage{comment}

\journal{Journal of Reliability Engineering \& System Safety}

\begin{document}
	
	\begin{frontmatter}
		
		\title{Generalized conservative confidence bounds for the reliability of software-based systems with different operational and test profiles}
		
		\author{Peter Bishop, Andrey Povyakalo}
		\address{City St George's, University of London, London EC1V 0HB}

\begin{abstract}
Assessment of reliability of software-based systems is a critical component of industrial PSA/PRA.
The paper presents a substantial generalization of the interval reliability estimate method for a new operational profile that was published 
%in a previous issue of this journal.
earlier. The generalization comprises three conservative estimation algorithms that are applicable given different constraints on the type of prior operational experience that is available. These algorithms eliminate the need for numerical optimization and/or statistical simulation to derive a bound. In addition, the algorithms are applicable whether or not failures were observed in past operation.
These estimation methods were validated with numerical simulation using known failure rates and a range of different test and operational profiles. A comparison of the confidence bound estimates showed that the least conservative estimates were produced using a projection method for mapping prior usage observations to the new profile. The results from the new estimation method are consistent with earlier research where a conservative bound was derived for new operational profile when zero failures are observed.  

This method could enable prior operating experience data to be reused to estimate reliability for any new operational context.

\end{abstract}

\begin{keyword}
	Statistical testing \sep Confidence bounds \sep  Software reliability 
\end{keyword}

\end{frontmatter}

\section{Introduction}
    Assessment of reliability of software-based systems is a critical component of industrial PSA/PRA \cite{iaea2018}.
	There are many embedded software-based products (such as plant actuators and transmitters) that have operated satisfactorily over many years, yet lack any explicit qualification or certification to show that the firmware meets the standards set for products to be deployed in safety-related applications such as IEC 61508 \cite{iec61508:2010} and IEC 62138 \cite{iec62138:2018} 
    %and safety-critical systems where zero failure are required in past usage \cite{ehrenberger1985statistical,parnas1991assessment,may1995}. 
    While past operating experience may be used to support a claim that the product software is adequately reliable, this evidence can only be used if the planned operating context exactly matches previous usage. 

    To address this issue, this paper presents a substantial generalization of the interval reliability estimate method published in a previous issue of this journal \cite{bishop2017deriving} which takes account of different levels of uncertainty in the information available from prior usage or testing, namely:
         
    \begin{itemize} 
    \item The details of prior failure data and operational profile are unknown. Only a worst case estimate of the change in profile for the new context is available, together with a confidence bound of the overall system reliability for usage in the old context.
    \item The details of prior usage and failures are unknown but confidence bounds are available for each mode of operation together with information about the new operating context.
    \item The details of prior usage and failures are known for each operating mode together with information about the new operating context.
 \end{itemize}
% based on a new method of projecting observations from testing or previous operational use (including prior failures) onto any given operational use of the system.
 The final method implements a new approach that effectively ``projects'' the testing observations onto the new operational profile, and then uses  the ``projected '' observations to calculate the confidence bound for the overall system reliability. 
 
 	All three methods differ from conventional approaches where observations using the new profile are required. For example, statistical testing that is used for assuring safety-critical systems \cite{ehrenberger1985statistical,parnas1991assessment,may1995} must use tests that exactly match the intended operational profile and no failures must occur during the test campaign. 
    %In addition, such tests are limited to demand-based systems to derive a probability of failure on demand ({\em pfd}).
    
	By contrast, analysis of prior operational experience requires no explicit testing, failures are permitted, and confidence bounds can be derived for the probability of failure per year ({\em pfy}) as well as {\em pfd}. Estimates of {\em pfy} are feasible when many thousands of identical products have operated over several years so, given records of product failures, there is sufficient operating time to derive {\em pfy} confidence bounds of the order of $10^{-2}$ to $10^{-3}$.
	
	In this paper, we present models that derive conservative reliability bounds subject to the constraints on information about prior usage described above. These models eliminate the need for numerical optimization and/or statistical simulation to derive a bound. Their accuracy is evaluated using simulation and compared against the use of direct testing based on the new profile.
  	
\section{Definitions}
The cumulative operational experience in different operating modes $i=1 \ldots m$ can be characterised by an execution profile vector $\mathbf n$ where:
 \begin{eqnarray}
 \mathbf{n} =&({n_1}, {n_2}, \dots, {n_m})';&
 \end{eqnarray}
Where $n_i$ represents either: the number of demands or the number of time unit intervals (e.g. hours), executed in mode $i$.
The cumulative execution profile based on prior operating usage is characterised as a vector $\mathbf t$ where
\begin{equation}	
t_i = n_i/N_t, ~~i=1 ...m \label{eqn:Nt} 
\end{equation}
and $N_t$ is the cumulative usage in all operating modes, i.e.
\begin{eqnarray}
N_t =&\sum \mathbf{n}.~~~~~~~~~~~~~~~&
\end{eqnarray}
The observed failures, distributed over the different operating modes are characterized by a failure vector $\mathbf{k}$ where 
 \begin{eqnarray}
  \mathbf{k} =&({k_1}, {k_2}, \dots, {k_m})'&
 \end{eqnarray}
and the total number of failures is:
 \begin{eqnarray}
K_t= &\sum \mathbf{k}.~~~~~~~~~~~~~~~&
\end{eqnarray}
The deployment of the product in a new context is characterized by a vector $\mathbf p$:
 \begin{equation}
 \mathbf{p} =  (p_1, p_2, \dots , p_m)',
 \end{equation}
where $p_i$ represents the probability of operating mode $i$.

%Given the past usage profile $\mathbf t$, the observed failures $\mathbf k$ and a different operating profile $\mathbf p$, we need to derive the confidence bounds on the product failure probability, $Q_p$.
Given different levels of uncertainty, e.g. whether $\mathbf k$ and $\mathbf n$ are known or not, we need to derive the confidence bounds on the product failure probability, $Q_p$. 
In the next section, we define the standard confidence limit given the available data. However the limit can only be estimated numerically. The following section presents three conservative confidence bound algorithms that eliminate the need for numerical optimization and/or statistical simulation.

\section{Exact Confidence Limit} 
The probability of observing up to $k$ failures in $n$ trials for a given probability of failure $q$ is determined by the cumulative binomial distribution $B(k,n,q)$ where
\begin{equation}
B(k, n, q) = P(K \le k | q)= \sum_{x=0}^{k} \binom{n}{x} q^x(1 - q)^{n - x}. 
\end{equation} \label{eqn:binom_prob}
For a one-sided  Clopper-Pearson $(1-\alpha) \times 100\%$ confidence interval \cite{10.1093/biomet/26.4.404}, the 
upper confidence limit value
$q_u$
satisfies
\begin{eqnarray}
B(k, n, q_u) =& \alpha
\label{eqn:binom_hi}
\end{eqnarray}
For the original test profile $\mathbf{t}$, $K_t$ failures were observed in $N_t$ trials, so the upper confidence 
bound for the product failure rate $Q_t$
is determined by:
\begin{eqnarray}
B(K_t, N_t, Q_{t,u}) =& \alpha
\label{eqn:binom_HI}
\end{eqnarray}
For a new profile $\mathbf{p}$, the derivation of the exact confidence limits for the product failure rate $Q_p$ is more complex. 
The upper bound of the $(1-\alpha)\times 100\%$ confidence region, $D_0$, is determined by:
\begin{eqnarray}
&&D_{0,u}(\mathbf{k}, \mathbf{n}) = \left\{ \mathbf{x} \mid  
\prod_{i=1}^m B(k_i,n_i,x_i) \ge \alpha
\right\}.
\end{eqnarray}
The failure probability vector $\mathbf x_u$ represents a point on the $(1-\alpha)\times 100\%$ upper confidence region boundary where 
\begin{eqnarray}
&& \prod_{i=1}^m B(k_i,n_i,x_{u_i}) = \alpha
\label{eqn:alpha_lim}.
\end{eqnarray}
There are many failure probability vectors $\mathbf x_u$ on the outer surface of the confidence region $D_0{_u}$ that satisfy (\ref{eqn:alpha_lim}). To be conservative, we need to find the worst case failure probability vector $\mathbf x_u$ that maximizes the upper confidence limit value for the new profile, $\mathbf p$.
The bounds have to be determined by multi-dimensional numerical optimization, subject to the confidence limit constraint in (\ref{eqn:alpha_lim}), where 
\begin{equation}
   Q'_{p,u}= \max \sum x_{u_i} p_i  = \max (\mathbf{x_u \cdot p})\label{eqn:product}
 \end{equation}
While a numerical solution is exact, it does not permit any general conclusions to be drawn about the variation of $Q_p$ for variations in operational profile $\mathbf p$. 
The alternative approach is to identify analytic approximations of the confidence bounds  on $Q_p$. With analytic bounds, we can draw general conclusions about the impact of profile change and incomplete knowledge of past operational use.

\section{Alternative Conservative Confidence Bound Algorithms}\label{sec:approx_methods}
In this section we present alternative analytic confidence limit approximations that are conservative, i.e. have wider confidence intervals than the exact solution using numerical optimisation. These methods are presented in order of decreasing uncertainty about details of the testing observations and operational usage profile leading to increasing order of accuracy.

\subsection{Worst case scale factor}\label{sec:wc_scale}

The interval estimate suggested in this section is applicable when
\begin{itemize}
    \item the testing observations are only presented by a single statistic - the confidence bound of the system reliability in the testing environment,
    \item the detailed operational usage profile is unknown and
    \item the difference between the profiles is described by a single parameter - {\em the scale factor}. 
\end{itemize}

The uncertainty about the testing observations and operational profile result in the higher conservatism of the estimate.

If we knew the true failure probability $\mathbf q$ in each mode of use, the failure probabilities of the product under usage profiles $\mathbf t$ and  $\mathbf p$ are:  
\begin{eqnarray}
&  Q_t &= \sum_{i=1}^m q_i t_i\\
&  Q_p &= \sum_{i=1}^m q_i p_i
\end{eqnarray}
The worst case increase in $Q_p$ relative to $Q_t$ is
\begin{eqnarray}
&  Q_p &= \sum_{i=1}^m q_i p_i \nonumber \\
&&= \sum_{i=1}^m q_i\frac{p_i}{t_i} t_i  \nonumber\\
&&\le \max_{i=1 \ldots m}\frac{p_i}{t_i}\sum_{i=1}^m q_i t_i = S.Q_t \label{boundQu0}
\end{eqnarray}
where
\begin{eqnarray}
&& \label{eqn:Smax} S = \max_{i=1 \ldots m}\frac{p_i}{t_i}
\end{eqnarray}
So if a statistical analysis,  
\eqref{eqn:binom_HI}, can establish a single-sided confidence interval on $Q_t$ of
$[0 ,Q'_{t_u}]$ under the test profile $\mathbf t$, the confidence interval for $Q_p$ under the operational profile test profile $\mathbf p$ will definitely lie within: 
\begin{eqnarray}
&& [0,SQ'_{t_u}] \label{eqn:wc_scale}
\end{eqnarray}

\subsection{Bounding box confidence interval}\label{sec:bounding_box}

The estimate suggested in this section is applicable when:
\begin{itemize}
    \item the operational usage profile $\mathbf p$ is known;
    \item the details of the testing observations $\mathbf k$ and $\mathbf n$ are unknown and only presented by upper confidence bounds for the true value probabilities $q_i$ for each mode of use $i$.
\end{itemize}

The upper confidence 
bounds for the failure probability $q_i$ in each dimension $i$ are 
\begin{eqnarray}
&& q'_{u,i} = \max_{\mathbf{q} \in D_0}(q_i),~i=1 \ldots m. 
\end{eqnarray}
where confidence 
bounds $q'_{u,i}$  for each dimension, $i$, are calculated in the conventional way (\ref{eqn:binom_hi}).

Since the random event $\mathbf{q} \in D_0$ implies all the random events: 
\begin{eqnarray}
&& \label{confq_D0} 
0 \le q_i \le q'_{u,i},~i=1 \ldots m;
\end{eqnarray}
it follows that:
\begin{eqnarray}
&& 0 \le \sum_{i=1 \ldots m}^m q_i p_i \le \sum_{i=1 \ldots m}^m q'_{u,i} p_i , 
\end{eqnarray}
resulting in the following (conservative) confidence intervals:
\begin{eqnarray}
&& \label{confq} P \left(
0 \le q_i \le q'_{u,i} \right) \ge 1- \alpha,~i=1 \ldots m;
\end{eqnarray}

The confidence interval containing the actual failure probability under profile $\mathbf p$, $Q_{p}=\mathbf q \cdot \mathbf p$ is 
\begin{eqnarray}
&& P \left( \mathbf 0 \le Q_{p}  \le \mathbf q'_u \cdot \mathbf p  \right) \ge 1 - \alpha. 
\end{eqnarray}

\subsection{Black-box subsetting}\label{sec:black_box}

The estimate suggested in this section presumes the details of the operational profile $\mathbf p$ and testing observations $\mathbf{k, n}$  known.

The suggested method of estimation effectively ``projects'' the testing observations $\mathbf{ k, n}$ onto the operational profile\footnote{ relying on the invariance of the probabilities of failures $\mathbf q$ in the testing and operational profiles} and use  the ``projected'' observations $\mathbf{\hat{k}_p, \hat{n}_p}$ to calculate the confidence bound for $Q_p$. 

If we view the overall system as a ``black-box'', we can compute conservative bounds on the failure probability per interval, based on the sum of observed failures $K$ and sum of intervals $N$. 

For the original profile $\mathbf t$, the probability of observing up to $K_t$ failures is: 
\begin{equation}
P(K \le K_t | Q_t) = B(K_t,N_t,Q_t),
\end{equation}
where the system failure probability, $Q_t$, is the profile-weighted average of the (unknown) operating mode failure probabilities, $\mathbf q$, i.e.:
\begin{equation}
 Q_t = \mathbf t \cdot \mathbf q.
\end{equation}
For a new profile, $\mathbf p$, there are no direct observations of parameters $K_p, N_p$, but they can be approximated by scaling the observed failures, $\mathbf k$ and tests, $\mathbf n$, according to the new profile $\mathbf p$ as follows:
\begin{eqnarray}
	&& K_p/N_p \approx Q_p \approx \hat{Q_p} = \sum_{i=1}^m k_i p_i / n_i \\
	 \textrm{ or } \nonumber \\
	&& \label{Kp}K_p \approx \hat{K}_p = N_p \hat{Q}_p = N_p \sum_{i=1}^m \hat{k}_{p,i}= N_p \sum_{i=1}^m k_i p_i / n_i, \\
	&& \hat{k}_{p,i} = k_i N_p p_i / n_i,~~i=1 \ldots m. 
\end{eqnarray} 

In order to avoid unanticipated effects from unobserved data, the estimates must never be greater than the original observations, i.e.
\begin{eqnarray}
	& k_i \ge \hat{k}_{p,i} &= k_i N_p p_i / n_i,~~i=1 \ldots m;\\
	 \textrm{ simplifying and rearranging } \nonumber \\
	& N_p \le \frac{n_i}{p_i} &= N_t \frac{t_i}{p_i}, ~~i=1 \ldots m; \\
		 \textrm{ hence from \eqref{eqn:Nt}} \textrm{ and } \eqref{eqn:Smax} \\
   	&  N_p \le \hat{N}_p &= N_t \left(\min\frac{t_i}{p_i} \mid~ i=1 \ldots m\}\right)  \nonumber\\
        &&= \frac{N_t}{S}; \label{eqN0}\\
	& \hat{K}_p &= \frac{N_t}{S}\sum_{i=1}^m k_i t_i / (p_i N_t) \nonumber \\
&& = \sum_{i=1}^m \frac {k_i t_i}  {p_i S}\label{eqn:BB_Kp} 
\end{eqnarray} 
If we define the change in profile between $\mathbf t$ and $\mathbf p$ as a vector $\mathbf s$ where:
\begin{equation}
    s_i = \frac{p_i}{t_i},~~~i = 1 \ldots m,
\end{equation}
then \eqref{eqn:BB_Kp} can be reformulated as
\begin{equation}
    \hat{K}_p = \frac{\mathbf{k} \cdot \mathbf{s}}{S}.
\end{equation}
It should also be noted that in general, the computed parameters of the estimated subset of observations $\hat{K}_p$ and $\hat{N}_p$ will not be integer values.  For a conservative upper bound, failures are rounded up to a whole integer, $\lceil \hat{K}_p \rceil$, while the number of demands is rounded down, $\lfloor \hat{N}_p \rfloor$. 

Thus, a one-sided conservative (Clopper-Pearson \cite{10.1093/biomet/26.4.404}) Binomial confidence interval  
$[0 , \hat{Q}_{p, u}]$ for $Q_p$ is calculated as solutions for
the equation:
\begin{eqnarray}
	&& \label {upr} B(\lceil \hat{K}_p \rceil , \lfloor \hat{N}_p \rfloor, \hat{Q}_{p, u})= \alpha.
\end{eqnarray} 

\section{Accuracy Assessment}
\subsection{Test Environment}
To assess the accuracy of these approximation methods under different conditions, we implemented a test environment using the R statistical package. The test environment can vary the number of failure modes $m$ (``bins''), the exact failure rate  per bin, $\mathbf q$, the number of prior executions per bin, $\mathbf n$ (and hence the prior profile $\mathbf t$) and the new operational profile, $\mathbf p$. 

In each simulation sample, for every bin, a random number of failures $\mathbf k$ were generated  for $\mathbf n$ tests using the exact failure rate values $\mathbf q$. Based on the observed bin failures, the $(1-\alpha) \times 100\%$ upper
confidence limits were calculated using the approximation methods described in Section \ref{sec:approx_methods}. 

This simulation was run for a specified number of samples,  $n_{samp}$, to generate a distribution of upper 
bound values.

For comparison purposes, we also derived the upper
confidence bound for $Q_p$ by performing $N_p$ direct tests on the system under profile $\mathbf p$. As in the previous simulations, the confidence bound distribution was obtained by $n_{samp}$ trials.

 If the confidence bound method is unbiased, we would expect only 
 $(\alpha \times 100\%)$ of the upper bound estimates $Q_{p,u}$ to be below the actual system failure probability $Q_p$. To check the estimation bias visually, the cumulative distributions for each method are plotted on a graph, together with  the confidence bound distributions that would have been derived by performing $N_p$ direct tests under profile $\mathbf p$ (labeled $Q_p\_direct$).
 
 The graph also shows the location of the true value $Q_p)$. 
 
 An unbiased cumulative distribution should reach the  $\alpha \%$ level at the true $Q_p$ value.
 
\begin{figure}[h]
	\begin{center}
		\includegraphics[width=0.8
  \textwidth]{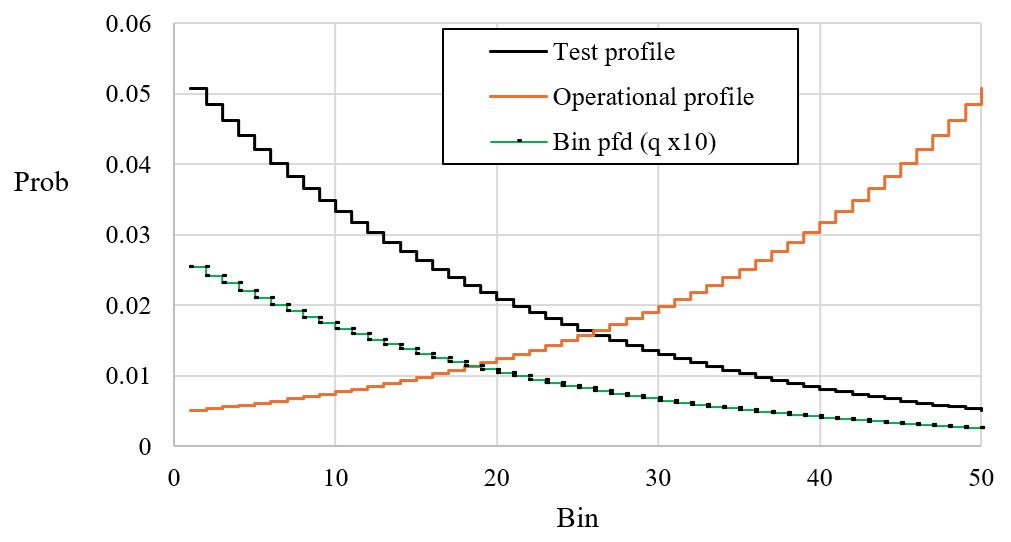}
	\end{center}
	\caption{Example test, operate and bin failure profiles}
	\label{fig:profile_eg} 
\end{figure}

 To examine the accuracy achieved under different scenarios, exponentially distributed profiles can be generated for $\mathbf q$, $\mathbf t$ and $\mathbf p$ using different range ratio values. A profile with range ratio $r$ has a value in bin~$1$ that is $r$ times the bin $m$ value, and the intermediate bin values are exponentially distributed. These distributions are illustrated in Fig.\ref{fig:profile_eg} where \textit{t\_ratio}$=10$ and \textit{p\_ratio}$=0.1$. The figure also shows a scaled version of the bin \textit{pfd} with which has a $q\_ratio=10$. 

Regardless of the range chosen, the mean value of $\mathbf q$ is determined by another test parameter $q_{mean}$. With this profile generation method, the maximum and minimum profile values will be the same for the inverse ratio, e.g. $r=0.1$ and $r=10$, but the bin profile values across the bins are transposed. If $r=1$, the profile values will be the same for all bins.  

\subsection{Test Results}

All the comparison tests were performed using: 
\begin{itemize}
\item $N = 500,000$ prior execution intervals.
\item $\mathbf q$ vectors with a mean value of $q_{mean}=0.001$.
\item $\alpha=10$\%
, so there should be a 10\% 
chance the upper bound is below $Q_p$.
\item $n_{samp}=1000$ random samples of the $\mathbf k$ vector.
\end{itemize}

\begin{figure}[h]
	\begin{center}
		\includegraphics[width=0.8
  \textwidth]{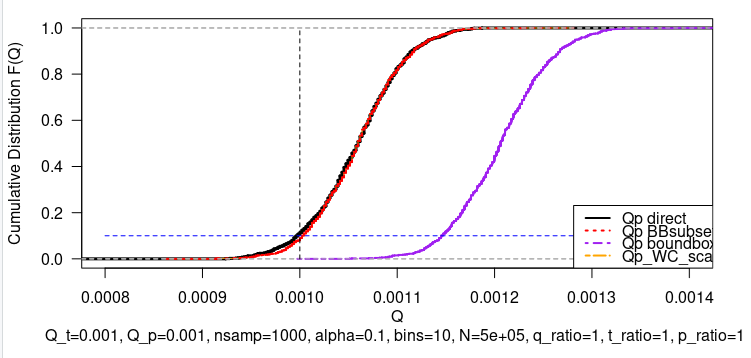}
	\end{center}
	\caption{Bound estimation comparison: flat profile, bins=10}
	\label{fig:flat_10_boundcompare} 
\end{figure}

The first test compares performance of the estimation methods with flat profiles for  $\mathbf q$, $\mathbf t$ and $\mathbf p$ (so that $Q_p=Q_t=q_{mean}=0.001$) with a bin size of $m=10$ as shown in Fig.~\ref{fig:flat_10_boundcompare}. 

The upper bound distribution for $Q_{p,Direct}$ (the black line) represents the ``ideal'' distributions we would expect if the system was directly tested with $N_p$ tests under profile $p$. The exact value of $Q_p$ is shown by the vertical line in the graph. We can see that the upper
distributions intersect with the upper
confidence limits precisely at $Q_p$. This this indicates that the samples are unbiased.

The subsetted black-box ($Q_{p,BBsubset}$) and worst case scale factor ($Q_{p,WCscale}$) estimation methods produce virtually identical distributions (so they overwrite each other on the graph). These distributions are very close to the $Q_{p,Direct}$ distribution, which is not surprising as there has been no change in profile. 

The bounding-box ($Q_{p,Boundbox}$) distribution has much wider confidence bounds than the ideal $Q_p$ distribution. The method computes bounds based on the $\mathbf{k,n}$ values for individual bins, so the number of failure events is reduced which widens the confidence bounds. 

\begin{figure}[H]
	\begin{center}
		\includegraphics[width=0.8\textwidth]{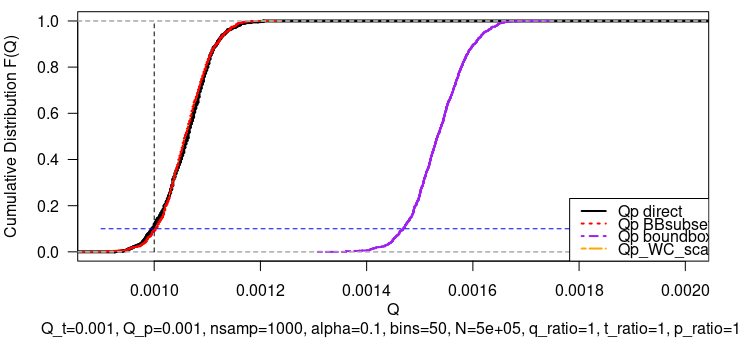}
	\end{center}
	\caption{Bound estimation comparison: flat profile, bins=50}
	\label{fig:flat_50_boundcompare} 
\end{figure} 

Fig.~\ref{fig:flat_50_boundcompare} shows the results of repeating the simulation using 50 bins instead of 10 bins. We can see that the bounding-box confidence limit is greater than in Fig.~\ref{fig:flat_10_boundcompare}. In the worst case (where the profiles of $q$, $t$ and $p$ are flat), the increase in the bounding box confidence limit is proportional to ${m}^{0.5}$.

In the following examples, the $\mathbf t$ and $\mathbf p$ profiles are non-uniform. This results in distributions becoming quite ``notchy'' for the methods that interpolate a subset of the profile $\mathbf t$ failures in the new profile $\mathbf p$.

\begin{figure}[H]
	\begin{center}
		\includegraphics[width=0.75\textwidth]{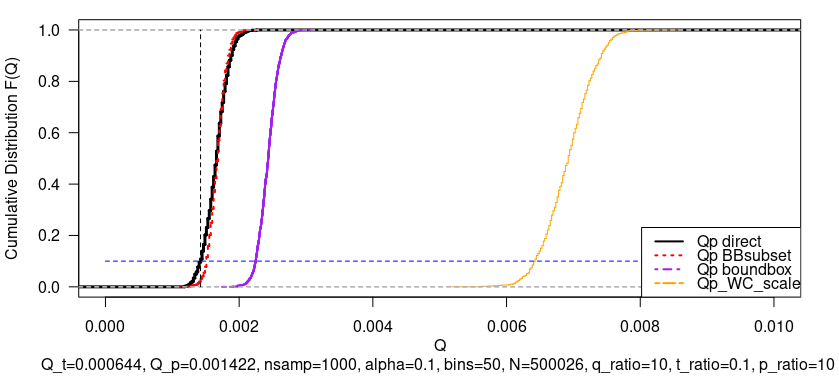}
	\end{center}
	\caption{Bound estimation comparison: $Q_p \gg Q_t$, bins=50}
	\label{fig:q_bias_to_p_bins_50} 
\end{figure}

In Fig.~\ref{fig:q_bias_to_p_bins_50}, the test profile $\mathbf t$ is biased toward the first bin while the new profile $\mathbf p$ and the actual bin failure rates $\mathbf q$ are biased towards the last bin so that $Q_p \gg Q_t$. 

With this configuration, the $Q_{p,Direct}$ distribution is still unbiased but the subsetted black-box ($Q_{p,BBsubset}$) departs from the ideal distribution as the $\alpha = 10\%$ limit value is greater than $Q_p$.  

Compared to Fig.~\ref{fig:flat_50_boundcompare}, the bounding-box estimate, $Q_{p,Boundbox}$ is much closer to the $Q_{p,BBsubset}$ bound. 
This is because the skewed distribution of the new profile $\mathbf p$ means that the system failure rate is effectively determined by a smaller number of bins. In an extreme scenario where only one bin is selected by the  $\mathbf p$ vector, the bounding-box confidence limits would agree with the other two methods. 
It can also be seen that the worst case scale factor method ($Q_{p,WCscale}$) produces the most extreme results (where the 90\% upper confidence bound is more than four times greater than $Q_p$).

\begin{figure}[H]
	\begin{center}
		\includegraphics[width=0.7\textwidth]{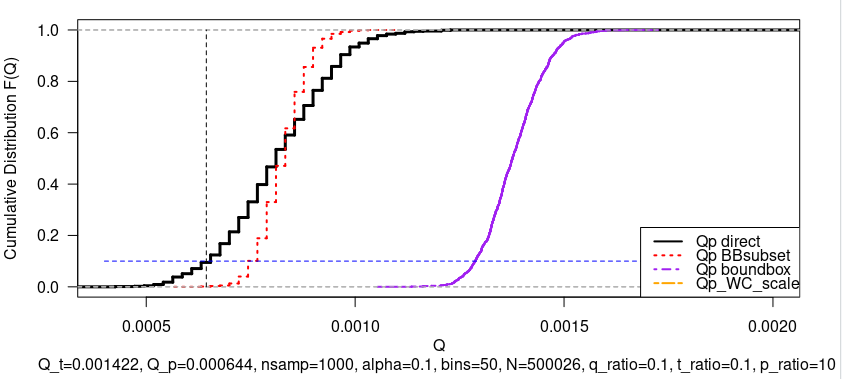}
	\end{center}
	\caption{Bound estimation comparison:  $Q_p \ll Q_t$, bins=50}
	\label{fig:q_bias_to_t_bins_50} 
\end{figure}

The converse scenario is shown in Fig.~\ref{fig:q_bias_to_t_bins_50}, where the test profile $\mathbf t$ and the actual bin failure rates $\mathbf q$ are biased toward the  first bin while the new profile $\mathbf p$ is biased towards the last bin. Since the new profile is focused on the bins with the lowest failure rates, $Q_p \ll Q_t$.

 Again, the subsetted black-box departs from the ideal distribution and is even more ``notchy'' than Fig.~\ref{fig:flat_50_boundcompare} as the band of potential failures is smaller than the previous scenario. 

Like the previous scenario shown in Fig.~\ref{fig:q_bias_to_p_bins_50}, the bounding-box estimate is closer to the other approximation methods because the bias in the $\mathbf p$ vector reduces the effective number of bins. In addition, the worst case scale factor upper bound is so extreme it is outside the display range of the graph. 

Both Fig.~\ref{fig:q_bias_to_p_bins_50} and Fig.~\ref{fig:q_bias_to_t_bins_50}  show that the subsetted black-box distribution is not "ideal" because it does not intersect the upper confidence limit level at $Q_p$ (unlike the unbiased $Q_{p,Direct}$ distribution ). Nevertheless, the median and mean confidence bound values are very similar to $Q_{p,Direct}$. 

This bias is to be expected with the subsetting approach where there is a linear scale-down of the observed failures from a larger population. With subsetting, the mean and standard deviation of each bin \textit{pfd} is determined by the tests under the original profile. By contrast, for direct testing, the standard deviation is inversely proportional to the square of the observed tests, so a direct observation of 4 times fewer failures, would increase the standard deviation of the bin \textit{pfd} by a factor of 2.

 As we can see, the ``ideal'' distribution is broader than the subsetted black-box confidence bound by around a factor of two. The linear 
 reduction the number of failures for the  $Q_p \ll Q_t$ and  $Q_t \ll Q_p$ test cases could easily account for the difference between the exact and subsetted black-box distributions.

To determine how the mean bound estimates would differ from the ideal bounds, the R script also calculated the mean confidence bound for different profile change scenarios, as shown in Tables \ref{tbl:mean_bound_flat}, \ref{tbl:mean_bound_qhi} and \ref{tbl:mean_bound_qlo}. 

\begin{table}[H]
	\caption{Mean confidence bounds: 50 bins, flat profile}
	\label{tbl:mean_bound_flat} 
	\begin{center}%\footnotesize
		\begin{tabular}{lcc}
		\hline
		Method & $Q_p$ & Upper\\
		\hline
            Direct &  0.001 & 0.00106 \\
            Subsetted black-box &  0.001 & 0.00106 \\
            Bounding box &  0.001 & 0.00126 \\
            Worst case scale &  0.001 & 0.00106 \\
        \hline
		\end{tabular}		
	\end{center}
\end{table}

\begin{table}[H]
	\caption{Mean confidence bounds: 50 bins, $Q_p \gg Q_t$}
	\label{tbl:mean_bound_qhi} 
	\begin{center}%\footnotesize
		\begin{tabular}{lcc}
		\hline
		Method & $Q_p$ & Upper\\
        \hline
Direct &  0.00142 & 0.00167 \\
Subsetted black-box &  0.00142 & 0.00167 \\
Bounding box &  0.00142 & 0.00243 \\
Worst case scale &  0.00142 & 0.00693 \\
        \hline
		\end{tabular}		
	\end{center}
\end{table}

\begin{table}[H]
	\caption{Mean confidence bounds: 50 bins, $Q_p \ll Q_t$}
	\label{tbl:mean_bound_qlo} 
	\begin{center}%\footnotesize
		\begin{tabular}{lcc}
		\hline
		Method & $Q_p$ & Upper\\
		\hline
            Direct &  0.000644 & 0.00081 \\
            Subsetted black-box &  0.000644 & 0.00083 \\
            Bounding box &  0.000644 & 0.00138 \\
            Worst case scale &  0.000644 & 0.01490 \\
        \hline
		\end{tabular}		
	\end{center}
\end{table}

In all cases, the subsetted black-box confidence bound estimates are close to those obtained by direct measurement, but are slightly greater in Table \ref{tbl:mean_bound_qlo}. This is to be expected as the rounding of the subsetted $\hat K_p$ and $\hat N_p$ values are in the conservative direction.

The worst case scale factor method has the most extreme confidence bounds for cases where there is a big variation in $p_i/t_i$. In our test scenarios, the worst case scale factor is $S=10.0$ and it can be seen that the worst case scale bounds in Tables \ref{tbl:mean_bound_qhi} and \ref{tbl:mean_bound_qlo} differ from the direct confidence bounds by an order of magnitude.

\section{Discussion}

\subsection{Relationship to Earlier Research}

The black-box subset method has similarities with {\emph importance sampling} \cite{hammersley1954poor, rosenbluth1955monte, kloek1978bayesian, tokdar2010importance}. As expressed in our notation, importance sampling uses a test profile $\mathbf t$ that is deliberately chosen to be different from the intended operational profile $\mathbf p$. Based on observations under profile $\mathbf t$, a scaled mean for profile $\mathbf p$ is calculated where $\hat{K}_{\mathbf p} = \sum k_{i_t} p_i/t_i$ instead of a direct sample $K_{\mathbf p} = \sum k_{i_p}$. This approach is useful if the intended distribution is hard to sample. Furthermore, if $\mathbf t$ is carefully chosen, the variance of $\hat{K}_p$ can be less than $K_p$. 

The main differences between importance sampling and our method are:
\begin{itemize}
     \item Importance sampling assumes it is possible to choose $\mathbf{t}$ to minimise variance, while our method assumes that the profile is already determined from prior operational experience.   
     \item Importance sampling ``invents'' observations whenever $p_i/t_i > 1$, while black-box subsetting discards some of the $k_{i_t}$ observations so the residual observations are consistent with profile $\mathbf{p}$.
    \item As a result, the number of tests $N_p$ used in the black-box reliability estimate is less than the original number of tests $N_t$, while importance sampling includes all $N_t$ tests.
\end{itemize}

Earlier research by Miller et al. \cite{miller1992estimating} proposed a ``test subset'' approach for discarding cases where the test profile was not the same as the usage profile. This method characterized the test profile in terms of the number of tests per bin, and tests were discarded across the bins, so the residual number of tests corresponded to the new profile, i.e. where $\mathbf n_p \propto \mathbf p$ (using our notation). This approach was part of a Bayesian modelling approach that could be applied when zero failures were observed. 

Bishop and Povyakalo \cite{bishop2017deriving} addressed the same problem using a frequentist\footnote{ a.k.a. Fisherian } approach for setting a confidence bound on the system failure rate for a new profile. While a different analytic approach was used, it was noted in \cite{bishop2017deriving} that the solution was equivalent to discarding test data so that $\mathbf n_p \propto \mathbf p$. This analysis went on to define a scale-up factor $S$ of the original confidence bound ($Q_{t,u}$) that was inversely proportional to the total number of tests remaining in the subset.

The worst case scale factor defined in \cite{bishop2017deriving} is directly equivalent to the worst case scale up factor $S$ defined in \eqref{eqn:Smax} where 
\[S=\max_{i=1 \ldots m} \frac{p_i}{t_i}.\]
Hence
\[Q_{p,WCscale}=Q_{p,u}=S Q_{t,u}.\]

The worst case scale factor rescaling method used in our current paper produces the same result for $K_t=0$ as in \cite{bishop2017deriving}, but is also applicable to cases where $Q_{t,u}$ is computed from tests where $K_t>0$.

The subsetted black-box method presented in this paper is a more general approach where the $\mathbf n$ and $\mathbf k$ values are subsetted using reduction factors $\mathbf s / S$ to create a reduced $\hat{\mathbf n}_p$ and $\hat{\mathbf k}_p$ values that fit the new profile $\mathbf p$. It is also obvious that if $\mathbf{k}_t= \mathbf 0$ then $\hat {\mathbf k}_p= \mathbf 0$ for any new profile, the subsetted black-box method produces the same confidence bound given in the earlier paper \cite{bishop2017deriving} by solving $B(0,N_p,Q_p)$ for the required confidence levels. 

\subsection{Conservatism of the Approximation Methods}

As all the approximate confidence bound methods are conservative, it is always conservative to take the best estimate out of all the approximate methods.

In practice however, the simulation tests showed that the ``subsetted black-box'' method produces the best confidence bound estimates -- except for the trivial case where the profile does not change. 

In addition, \ref{app:bbq_variance} shows that the variance of the subsetted black-box estimate, $\hat Q_{p,Direct}$, is no greater than the variance of the black-box estimate, $\hat Q_{p,Direct}$, that would be obtained using $\hat{N}_p$ tests matching the new profile $\mathbf p$, i.e.: \[Var(\hat Q_{p,BBsubset} ) \le  Var(\hat Q_{p,Direct}).\]
But the rounding of non-integer $\hat K_p$ and $\hat N_p$ values increases the estimate of the mean value, i.e.: 
\[Q_{p,BBsubset}) \ge Q_{p,Direct}).\] 
So taking account of the differences in mean and variance values, the confidence bound for $Q_{p,BBsubset}$ can be greater than $Q_{p,Direct}$ when $\hat K_p$ is relatively small as shown by the simulation results in Table \ref{tbl:mean_bound_qlo} .

The worst case level of conservatism occurs when the subsetted $\hat K_p \ll 1$. Fractional values $\hat K_p$ values are rounded up to one, so the worst case increase due to the rounding can be computed using (\ref{upr}) to derive $Q_p$ for $\hat K_p =0$ versus $\hat K_p =1$. For example, for $\hat N_p=100$ and $(1-\alpha) = 90\%,~95\%,~99\%$, the increase in the $Q_p$ bound is: $68\%,~58\%,~43\%$ respectively.

\subsection{Practical Applications}

Based on the comparisons of alternative approximation methods presented in this paper, the subsetted black box approximation method is probably the best choice. it is simple to compute, and produces similar confidence bounds to those that would be obtained with a direct black-box test using ${N}_p$ tests matching the new profile $\mathbf p$.

For cases where we only know the total failures and execution intervals ($K_t$ and $N_t$), it may be feasible to use the worst case scale factor method if it is possible the estimate the scale factor $S$. As we have seen in the simulations, the worst case bounds can significantly over-estimate the confidence limit under a new profile, i.e. by an order of magnitude (or more).

The domain of application for these approximate confidence bound methods is potentially quite broad. As noted in the introduction, an ``interval'' could be interpreted as a unit of operating time (such as a year) or specific events during operations (such as ``demands'').

One specific example where this approach could be applied is in modeling the safety of autonomous vehicles (AVs) \cite{kalra2016driving, zhao2019assessing}. One proposed approach considered evidence of successful operation in one operating environment is used to assess safety in a different operational environment (such as robo-taxis operating in a different city) \cite{chakherlou2022arguing}. The method used conservative Bayesian inference (CBI) using prior constraints to estimate safety in the new environment prior to deployment. The subsetted black-box method could provide an alternative approach where a prior \textit{pfd} can be derived for the new environment to a given confidence. In this example application, the ``bins'' would be different AV "demands'' like traffic lights and junctions combined with driving conditions (day/night, rain/snow, etc.). The profiles for the old and new environments, $\mathbf t$ and $\mathbf p$, would be the relative probability of each demand. These profiles can be estimated from pre-existing traffic data, and ``bin'' failure rates for AVs can be estimated from AV incident data in the current operating environment. Unlike the CBI approach used in \cite{chakherlou2022arguing}, this approach can accommodate non-zero ``failures'' such as minor injuries and low-speed collisions. The results of this analysis would also provide a prior estimate that could be used in a subsequent Bayesian analysis that takes account of subsequent operating experience in the new operational environment.

\section{Summary and Conclusions}

This paper seeks to address the problem that the reliability of software observed in one context cannot be assumed to apply in a different context.

Three approximation algorithms are presented that derive conservative confidence bounds for a new operational profile based on failures observed when executing under a different operational profile. 
The alternative algorithms were simulated using known failure rates for each operating mode. A comparison of the confidence bound estimates showed that the least conservative method was the
``subsetted black-box'' which effectively discards observations to make them fit the new profile. This new estimation method is consistent with earlier research where a conservative bound was derived for new operational profile when zero failures are observed.  

This method could enable prior operating experience data to be reused to estimate reliability in a new operational context for a wide range of applications.

\appendix 

\section{Variance Reduction with Subsetted test Data
%** 2
} \label{app:bbq_variance}
This analysis derives an inequality that shows the variance of the black-box approximation, $\hat Q_{p.BBsubset}$, using a subset of test data that matches profile $\mathbf p$ will never be be greater than the variance of a black-box estimate,
% $\hat Q_p$
$\hat Q_{p,Direct} =  K_p /N_p$ made using the same number of direct tests that conform to test profile $\mathbf p$). 

Using the notation defined earlier, it can be shown that:\\
~~\\
{\bf Theorem~1}
\begin{eqnarray}
&& \label{lem1}  Var(\hat Q_{p,BBsubset}) \le 
% Var(Q_p)
% Var \left(\frac{K_p}{N_p} \right)
Var (\hat Q_{p,Direct})
\end{eqnarray}	

\subsection*{\bf Proof}

With black-box subsetting, the number of tests, $N_p$, is fixed relative to $N_t$ for a given profile $\mathbf p$, i.e. it is an invariant, where: 
\begin{eqnarray}
%	& N_p &= \left\lceil \frac{N_t}{S} \right\rceil
    & N_p &= \left\lfloor \frac{N_t}{S} \right\rfloor
\end{eqnarray}
but the number of failures, $K_p$ and $\hat K_p$ are random variables where, for direct tests:
\begin{eqnarray}
	& K_p)&= Q_p N_p ; \\
%    & Var(K_p) &= K_p - K_p))^2/N_p = (Q_p - Q_p^2)/N_p
    & Var(K_p) &= K_p - K_p))^2 = (Q_p - Q_p^2)N_p; \\
    & Var(\hat Q_{p,Direct}) &= Var \left(\frac{K_p}{N_p} \right) = \frac{Q_p - Q_p^2}{N_p}.
\end{eqnarray}
while for the subsetted test data:
\begin{eqnarray}
    & \label{normE}\hat Q_{p,BBsubset}) &= \sum_{i=1}^m k_i) p_i / n_i = 
	\sum_{i=1}^m q_i p_i = Q_p; \\
	& \label{normV} Var(\hat Q_{p,BBsubset}) & = \sum_{i=1}^m Var(k_i) p_i^2 / n_i^2 =\sum_{i=1}^m q_i (1 -q_i) p_i^2 / n_i\\
	&&\le  \sum_{i=1}^m \frac{q_i (1 -q_i) p_i}{\min(n_i/p_i~|~ i=1 \ldots m)}  \\
	&&= \left( Q_p - \sum_{i=1}^m q_i^2 p_i  \right)\frac{1}{\min(n_i/p_i~|~ i=1 \ldots m)} \\
	&& \le \left(Q_p - Q_p^2\right) \frac{S}{N_t}\\
	&& = \left(Q_p - Q_p^2\right)\frac{1}{N_p}\\
    && = Var(\hat Q_{p,Direct})
\end{eqnarray}
Hence:
\begin{eqnarray}    
    Var(\hat Q_{p,BBsubset}) &\le Var({\hat Q_{p,Direct}})&~~~~~~~~~~
\end{eqnarray}
{\bf Q. E. D.}

\bibliography{paper_refs}
\bibliographystyle{elsarticle-num}

\end{document}